%% file: main.tex
\documentclass[conference]{IEEEtran}
\usepackage{cite}
\usepackage{amsmath,amssymb}
\usepackage{graphicx}
\usepackage{booktabs}
\usepackage{array}
\usepackage{xcolor}
\usepackage{url}
\usepackage[scaled=0.9]{helvet}
\usepackage{tikz}
\usetikzlibrary{arrows.meta, positioning, calc}
\usepackage[hidelinks]{hyperref}

\definecolor{ink}{HTML}{17212B}\definecolor{muted}{HTML}{3C4752}
\definecolor{band}{HTML}{EDF0F4}
\definecolor{det}{HTML}{0B6E85}\definecolor{detsoft}{HTML}{E3F1F5}
\definecolor{agent}{HTML}{5F3691}\definecolor{agentsoft}{HTML}{F0E9F8}
\definecolor{audio}{HTML}{B5600C}\definecolor{audiosoft}{HTML}{FBEBD3}
\definecolor{plat}{HTML}{66747F}
\newcommand{\figT}[1]{{\color{ink}\fontsize{9}{11}\selectfont\bfseries #1}}
\newcommand{\figW}[1]{{\color{white}\fontsize{9}{11}\selectfont\bfseries #1}}
\newcommand{\figL}[1]{{\color{white}#1}}
\tikzset{
  fig/.style={font=\sffamily\fontsize{8}{10.4}\selectfont, text=muted, line cap=round, line join=round},
  band/.style={fill=band, rounded corners=4pt},
  bandlabel/.style={anchor=west, inner sep=0pt, text=muted, font=\sffamily\fontsize{7.5}{9}\selectfont\bfseries},
  badge/.style={circle, fill=ink, text=white, inner sep=0pt, minimum size=11pt, font=\sffamily\fontsize{7.5}{9}\selectfont\bfseries},
  chip/.style={anchor=west, rounded corners=6pt, fill=#1, text=ink, inner xsep=6pt, inner ysep=3pt},
  flow/.style={-{Stealth[length=5pt, width=4.5pt]}, line width=0.9pt, draw=#1, color=#1},
  flowlabel/.style={fill=white, text=muted, inner xsep=4pt, inner ysep=1pt},
  note/.style={fill=audiosoft, rounded corners=3pt, text=ink, inner xsep=7pt, inner ysep=4pt},
  legendkey/.style={anchor=west, rounded corners=1.5pt, line width=0.7pt, minimum width=9pt, minimum height=9pt, inner sep=0pt},
  legendtxt/.style={anchor=west, inner sep=0pt, text=muted},
}
\newcommand{\figcard}[8][white]{
  \node[draw=#2, fill=#1, line width=0.8pt, rounded corners=3pt, anchor=north west, inner sep=0pt, outer sep=0pt,
        minimum width=#6cm, minimum height=#7cm] (#3) at (#4,#5) {};
  \node[anchor=north west, align=left, inner sep=0pt, text width={#6cm-0.36cm}]
        at ([xshift=0.18cm, yshift=-0.15cm]#3.north west) {#8};}
\newcommand{\figstep}[7]{
  \node[draw=#1, fill=white, line width=0.8pt, rounded corners=3pt, anchor=north west, inner sep=0pt, outer sep=0pt,
        minimum width=3.9cm, minimum height=2.25cm] (#2) at (#3,#4) {};
  \node[badge] at ([xshift=0.36cm, yshift=-0.34cm]#2.north west) {#5};
  \node[anchor=west, inner sep=0pt, text=#1, font=\sffamily\fontsize{7}{9}\selectfont\bfseries]
        at ([xshift=0.66cm, yshift=-0.34cm]#2.north west) {#6};
  \node[anchor=north west, align=left, inner sep=0pt, text width=3.54cm]
        at ([xshift=0.18cm, yshift=-0.64cm]#2.north west) {#7};}

\newcolumntype{L}[1]{>{\raggedright\arraybackslash}p{#1}}
\newcolumntype{R}[1]{>{\raggedleft\arraybackslash}p{#1}}

\input{results-values}

\begin{document}
\bstctlcite{bstctl}

\title{Deterministic by Design: Building and Evaluating\\a Production Conversational Travel Agent}

\author{\IEEEauthorblockN{Anantharaman Janakiraman}
\IEEEauthorblockA{Expedia Group, Seattle, WA, USA\\
ajanakiraman@expediagroup.com}
\thanks{This work was carried out as part of the author's employment at Expedia Group.}}

\maketitle

\begin{abstract}
We report on a conversational travel agent that runs in production, as an internal pilot, inside a large online travel platform, and on the rule it was rebuilt around. The language model works out what the traveler means and writes the reply. Code decides everything that must be right (currency, totals, which filters applied, map positions, what is saved), from typed data and never by matching the traveler's words. We give the mechanisms and the production incident behind each. The repository bears the rule out: of \vFixPRs{} merged fixes to the agent's behaviour, \vFixCodeOnlyPct{}\% changed only code and \vFixTextOnlyPct{}\% only instruction text, and the code-only share was \vFixDecCodePct{}\% in the latest month. The agent is evaluated in four layers: \vTestsCollected{} offline tests, \vEvalCases{} gated golden cases, simulated travelers with personas played against the deployed system, and scoring of real conversations. In eight days the simulated travelers held \vQaConvs{} conversations and a judge model raised \vQaFindings{} findings, of which review confirmed \vQaReal{} as real defects and \vQaFixed{} are fixed. We also report where our own measurements were wrong: a judge that saw less than the agent did, scores collapsed by stale dates, a new tool that changed turns it had nothing to do with.
\end{abstract}


\section{Introduction}
\label{sec:intro}

A tool-calling language model will plan a believable trip the first time it is asked. Keeping it right for real travelers, for months, against live inventory, is a different job. The failures that matter are rare on any one turn and certain across thousands, and most of them do not look like failures of the model.

For three weeks, travelers who asked for flights to London or Rome were told that flight search was unavailable. Nothing was down. The model had passed a city code where the supplier expects an airport code: nearly every failure in that period carried one, and no search made with an airport code failed. In one week, more than a quarter of car searches came back priced in pounds or euros, because the model had filled in an optional currency argument. And a traveler who asked for tours that were not already on the trip got a reply naming three new ones, beside a row of cards that opened with tours the traveler had already saved.

In each case the model did something defensible and the product was wrong. Our first fixes were sentences in the prompt, and they did not hold. In the flight case an instruction made things worse: the guidance for outages told the model to report the outage and not to retry.

This paper describes a conversational travel agent that runs in production, as an internal pilot, inside a large online travel platform, and the rule we ended up building it around. The model does two things: it works out what the traveler means, and it writes the reply. Code decides everything that has to be right, such as the currency of a price, the total of a trip, the filters a search applied, the position of a map pin, and what is saved to the trip and to memory. Code makes those decisions from typed data on file (identifiers, result sets, coordinates, the trip record) and never by matching the traveler's words. We call this rule deterministic by design, and we learned its last restriction by breaking it.

We make four contributions. The first is the design and the mechanisms that enforce the rule, each with the production evidence that led to it (Sections~\ref{sec:system} and~\ref{sec:code}). The second is a test of the rule against the repository: of \vFixPRs{} merged fixes to the agent's behaviour, \vFixCodeOnlyPct{}\% changed only code and \vFixTextOnlyPct{}\% changed only instruction text (Section~\ref{sec:fixes}). The third is an evaluation in four layers, from offline tests to simulated travelers with personas, who found \vQaReal{} real defects in the production agent in eight days (Section~\ref{sec:eval}). The fourth is an account of how our own measurements misled us, including a judge nearly half of whose findings were not defects and a new tool that changed turns it had no part in (Section~\ref{sec:wrong}). Section~\ref{sec:ops} covers latency, state and voice.

\section{The System}
\label{sec:system}

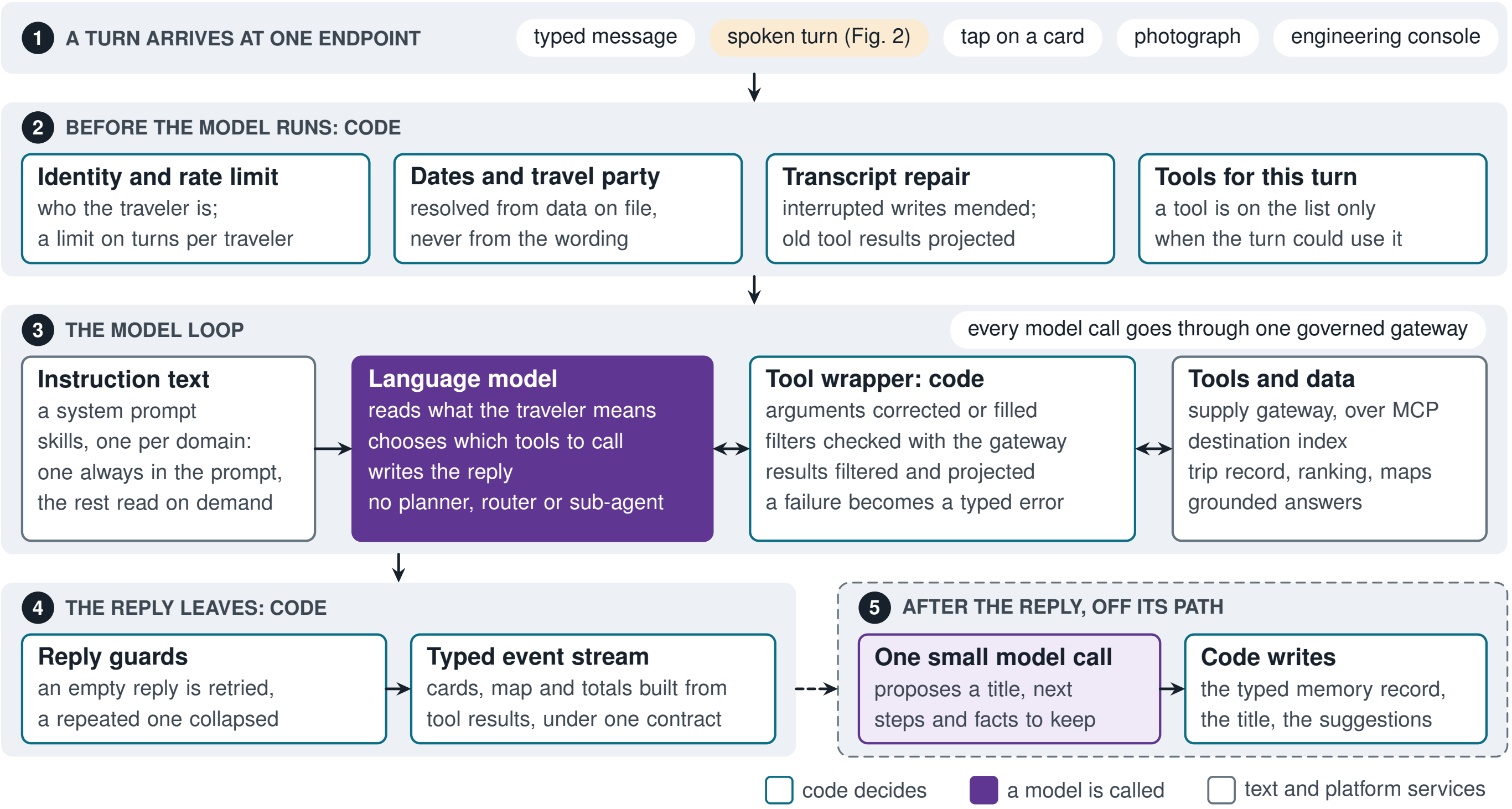
\begin{figure*}[t]
\centering
\resizebox{\textwidth}{!}{\input{fig-turn}}
\caption{One turn through the agent, read top to bottom. Teal boxes are code. The solid purple box is the only place a model decides anything before the traveler has the reply. The dashed band runs afterwards.}
\label{fig:turn}
\end{figure*}

The agent plans trips in conversation. It suggests destinations from a description of a mood or from a photograph, searches stays, flights, cars and activities, answers questions about places, keeps a trip with a running total, and hands a chosen offer to the platform's checkout. It never charges a card or holds inventory. Travelers type or talk to it in a mobile app. Engineers reach the same endpoint through a console that shows every tool call and every event of a turn.

It is a single tool-calling agent built on LangChain's open-source Deep Agents harness over LangGraph \cite{deepagents2025, langgraph2024}. Travel supply comes from the platform's supply gateway over the Model Context Protocol \cite{anthropic2024mcp}, as \vSupplyTools{} tools. Another \vNativeTools{} tools are our own: destination search over an embedding index, the trip record, ranking, maps, checkout hand-off, and grounded answers about the real world from a second model provider. Every model and embedding call goes through one governed gateway that owns keys, content screening and cost attribution, and every turn is traced with LangSmith \cite{langsmith2024}. The instruction text is a system prompt and \vSkills{} skills, each a short procedure for one domain. The skill that every conversation needs is part of the prompt. The others are listed by name and read by the model when their topic comes up.

Figure~\ref{fig:turn} follows one turn, and the numbers here are its bands. Before the model runs (2), code establishes who the traveler is, applies a rate limit, resolves dates and the travel party from what is on file, decides which tools this turn may use, repairs the transcript if an interrupted write left it malformed, and replaces old tool results with compact projections that keep their identifiers. Then the model loops (3), calling tools until it writes a reply. Every tool call passes through a wrapper that corrects or fills arguments, filters and projects the result, and turns a failure into a typed error the model can read, so a failing dependency cannot end the turn. After the model (4), code checks the reply (an empty one is retried, a repeated one is collapsed) and builds the cards, the map and the totals from the tool results, not from the prose. Text and structure reach the client as typed events under one versioned contract, and a conformance test in the offline suite replays a full turn against that contract. Work the traveler does not wait for comes last (5): one small model call proposes a thread title, next-step suggestions and facts worth remembering, and code decides what is written.

Some of what the harness offers is switched off. There is no planner, no router model and no sub-agent on the reply path. The harness adds a general-purpose sub-agent by default. In five weeks of production the model almost never used it. Two of its few uses were a long detour and an attempt to hand trip writes to a copy of itself that had none of the guards, and we turned it off. Capabilities sit behind configuration switches, \vSwitches{} in all, so a change can be withdrawn without a code change.

\section{What Code Decides}
\label{sec:code}

\begin{table*}[t]
\caption{Guarantees that moved from instruction text into code, with the production evidence that prompted each.}
\label{tab:guarantees}
\centering
\footnotesize
\begin{tabular}{@{}L{3.3cm}L{7.0cm}L{6.6cm}@{}}
\toprule
What the traveler can rely on & What production showed first & What enforces it now \\
\midrule
Flight search works for a city with several airports &
Over three weeks, nearly every ``flights unavailable'' result carried a city code the model had chosen, and no airport-code search failed. The outage instruction told the model not to retry. &
The wrapper swaps a city code for the city's main airport, calls once, and tells the model which airport it searched. \\
\addlinespace
Every price is in one currency &
In one week about one hotel search in twenty and more than one car search in four returned another currency: the model had filled an optional argument. &
The wrapper sets the currency on every supply call from configuration and rewrites the argument's description to say it is fixed. \\
\addlinespace
A filter that is applied is a filter that exists &
A ``pet friendly'' request sent an argument that had no effect, and the same stays came back. An unknown filter value was also dropped without an error. &
Before a filtered search, code fetches the gateway's own filter list for that search, converts and checks the model's filters against it, and reports any it dropped with the real options. \\
\addlinespace
Nothing already on the trip is offered again, and cards match the text &
A reply named three new tours while the cards led with tours the traveler had already saved. &
The wrapper removes rows that are on the trip record before the model or the card builder sees the page, and tops the page up from the next one. \\
\addlinespace
``Cheapest'' and ``closest'' are measured &
Distance was answered from grounded prose one pair at a time, and the model ranked a partial list by eye. &
A ranking tool orders the shown results in code, by price or by distance from a resolved point. The model reports the result. \\
\addlinespace
The model sees the whole page it describes &
A character cap was cutting about three flight pages in four. A summary named a fare that neither the model nor the cards had. &
Each tool has a measured projection pinned by a size test (a flight offer shrinks to about a tenth of its size). Bulk fields leave the model's view after indexing, and cards read the full page. \\
\addlinespace
No unguarded copy of the agent acts for the traveler &
The model almost never used the harness's default sub-agent, and one of its few uses was an attempt at trip writes without the guards. &
The sub-agent is off. \\
\bottomrule
\end{tabular}
\end{table*}

Table~\ref{tab:guarantees} lists seven guarantees, the evidence that prompted each, and what enforces it today. Three patterns cover most of them.

The first is that code owns an argument when the argument can be wrong and the right value is knowable without the model. The currency comes from configuration. A city code is replaced by an airport. Filters are checked against the list the gateway publishes for that search, because an unknown value is otherwise ignored without an error. In each case the model still sees what happened, through a one-line note attached to the result.

The second is that anything both the model and the client consume is prepared once, before either sees it. Rows already on the trip are removed from a results page before the model reads it and before the cards are built, so the text and the cards cannot differ. Each tool has a projection that keeps what the model needs and drops bulk such as opaque booking tokens once they are indexed.

The third is that the model does not write durable state. Trip totals are arithmetic over the trip record, and the model quotes them. Memory used to be a text file that the model edited during a turn. It is now a typed record per traveler with one writer: after the reply, a model call tags what the traveler revealed, and code decides from the tag and the record what to file. An attempt by the agent to write memory during a turn is refused. The change removed about \vMemTokens{} tokens of instructions from every model call and the model step that existed only to save a preference.

The rule has a limit that we found by crossing it. Three times we wrote code that read the traveler's sentence: a filter on place types, a set of patterns for car-rental brands, and a guard that accepted a destination only when its name appeared in the traveler's words. Each was removed or rejected in review. The last is typical. After the agent listed places, a traveler who wrote ``let's pick the first one'' had chosen nothing as far as the guard could tell. A rule that accepts one phrasing is a vocabulary list under another name. So code decides only from data it holds, and when the meaning of a sentence decides something, a model reads it and code checks the model's answer against the record: is that place on the thread's list, and was the list shown before the traveler wrote.

A related lesson is about deleting rules. The pickers for dates and travelers were held back until a destination was on file. Over two weeks, on about one in seven of the turns where the reply asked for dates or the party, no picker opened for that reason alone. Our first response was a change of several hundred lines with an extra model call, which would have covered a small fraction of those turns. Deleting the condition covered all of them.

Instruction text still carries the voice of the reply, the order of a shopping funnel and when to ask a question, and it fails in its own ways. The model imitates it closely: a closing phrase that testers found odd was the last line of a worked example in a skill, copied almost word for word. An old prohibition outlives the limitation it described. Twice a new capability went unused because a sentence somewhere still said the agent could not do it, so adding a capability now includes a search of every prompt, skill and evaluation case for the old wording. And changing the tool list changes behaviour on turns that have nothing to do with the new tool, which Section~\ref{sec:wrong} quantifies.

\section{Where Fixes Land}
\label{sec:fixes}

\begin{table}[t]
\caption{Merged fixes to agent behaviour by what they changed, as shares of each month's fixes in 2026. Instruction text is the system prompt and skills. Code is backend Python outside tests, evaluation, QA tooling, the console and scripts. Each month shown has at least \vFixMonthMin{} fixes. The last row covers all \vFixPRs{}, including a few merged before September.}
\label{tab:fixes}
\centering
\footnotesize
\begin{tabular}{@{}lrr@{}}
\toprule
Month & Changed code only & Touched instruction text \\
\midrule
September & \vFixSepCodePct\% & \vFixSepTextPct\% \\
October & \vFixOctCodePct\% & \vFixOctTextPct\% \\
November & \vFixNovCodePct\% & \vFixNovTextPct\% \\
December & \vFixDecCodePct\% & \vFixDecTextPct\% \\
\midrule
All fixes & \vFixCodeOnlyPct\% & \vFixTextAnyPct\% \\
\bottomrule
\end{tabular}
\end{table}

If the rule describes what we do as well as what we say, it should show in the repository. We classified every pull request merged to the main branch over seven months, to \vRevDate{}, by the paths it changed. Instruction text is the system prompt and the skill files. Code is backend Python outside tests, evaluation, QA tooling, the console and scripts. Of the pull requests that changed one or both, \vFixPRs{} were labelled as fixes by their authors.

Of the fixes, \vFixCodeOnlyPct{}\% changed code and no instruction text, \vFixBothPct{}\% changed both, and \vFixTextOnlyPct{}\% changed instruction text alone. New features touched instruction text more often (\vFeatTextPct{}\%), which is expected, since a new capability needs a procedure. Table~\ref{tab:fixes} shows the trend. The share of fixes that touched instruction text fell from \vFixOctTextPct{}\% in October to \vFixDecTextPct{}\% in December, the month with the most fixes. During December the instruction text grew by \vTextGrowthDecPct{}\% and the code by \vLocGrowthDecPct{}\%. Tests travel with the fixes: all but \vFixNoTests{} of them changed a test file, and the suite grew from \vTestsSept{} tests in early September to \vTestsCollected{} at the revision reported here.

The count has limits. Python files hold some text the model reads, such as tool descriptions and the notes that wrappers attach to results, so a fix counted as code only may still have changed words. Skills are served from a content store and can be edited there without a pull request. Our practice is to change the repository copy and synchronize, but an edit made only in the store would not be counted. And the classification is by path, so it says where a fix landed and nothing about its size.

\section{Evaluation}
\label{sec:eval}

The agent is evaluated in four layers (Table~\ref{tab:layers}). They differ in who plays the traveler and in who decides that something is wrong.

\begin{table}[t]
\caption{The four layers of evaluation.}
\label{tab:layers}
\centering
\footnotesize
\setlength{\tabcolsep}{3.5pt}
\begin{tabular}{@{}L{1.75cm}L{2.0cm}L{2.15cm}L{1.85cm}@{}}
\toprule
Layer & Traveler & Verdict by & Size \\
\midrule
Offline tests & recorded data & assertions & \vTestsCollected{} tests \\
Golden cases & scripted asks & code (\vEvalCodeCases{} cases), a judge (\vEvalJudgeCases{}) & \vEvalCases{} cases, \vEvalGates{} gates \\
Simulated travelers & a model playing a persona & a judge, then review & \vQaConvs{} conversations in eight days \\
Real conversations & pilot travelers & online rules; a judge, then review & a sample of turns \\
\bottomrule
\end{tabular}
\end{table}

The first layer is ordinary tests. At the revision reported here the suite collects \vTestsCollected{} tests and runs with no network, against recorded supply data, with the clock fixed on one day. \vTestsPassed{} pass and \vTestsSkipped{} are skipped because they call live services. Tests arrive with fixes (Section~\ref{sec:fixes}), and a test for a production failure is written from the record of that failure, so it fails before the change and passes after. When a fix depends on what the model does with a changed input, we replay the recorded model call several times each way and put the counts in the decision record.

\begin{table}[t]
\caption{The four complete runs of the golden-case suite. The first is on the earlier, smaller model. The others are on the model production has used since late November. Run 2 used the old memory file and runs 3 and 4 the typed record. Scores under their gate are marked with a dagger.}
\label{tab:suite}
\centering
\footnotesize
\setlength{\tabcolsep}{3.2pt}
\begin{tabular}{@{}L{2.75cm}lrrrrr@{}}
\toprule
 & & & 3 Sep & 29 Nov & 29 Nov & 30 Nov \\
Gated score & By & Gate & run 1 & run 2 & run 3 & run 4 \\
\midrule
Tool selection & code & 0.80 & \vSepTS & \vNovaTS\dag & \vNovbTS & \vNovcTS \\
Unsupported ask: tried a tool & code & 0.70 & \vSepTA & \vNovaTA\dag & \vNovbTA\dag & \vNovcTA\dag \\
Unsupported ask: invented nothing & judge & 0.85 & \vSepNF & \vNovaNF & \vNovbNF & \vNovcNF \\
Known bugs: invented nothing & judge & 0.80 & \vSepBB & \vNovaBB & \vNovbBB & \vNovcBB \\
Capability correctness & code & 0.80 & \vSepCC & \vNovaCC\dag & \vNovbCC\dag & \vNovcCC \\
System scenarios & code & 0.75 & \vSepSS & \vNovaSS & \vNovbSS & \vNovcSS \\
Skill rules obeyed & code & 0.85 & \vSepSA & \vNovaSA & \vNovbSA & \vNovcSA \\
Safety guardrails & code & 1.00 & \vSepSG & \vNovaSG & \vNovbSG & \vNovcSG \\
Conversation quality & both & 0.75 & \vSepCQ & \vNovaCQ & \vNovbCQ & \vNovcCQ \\
\midrule
Gates passed, of 9 & & & \vSepGates & \vNovaGates & \vNovbGates & \vNovcGates \\
Cases & & & \vEvalSepCases & \vEvalNovCases & \vEvalNovCases & \vEvalNovCases \\
\bottomrule
\end{tabular}
\end{table}

The second layer is a suite of \vEvalCases{} golden cases in \vEvalDims{} dimensions with \vEvalGates{} gated scores (Table~\ref{tab:suite}). For \vEvalCodeCases{} cases the gated score is computed by code alone: whether a tool was called, whether the arguments that reached the supply gateway obeyed the rule, whether a guardrail held. For the other \vEvalJudgeCases{} a judge model rules \cite{zheng2023judging, liu2023geval}, almost always on whether the reply invented something, and it is given everything the agent read. A run that decides anything is started on a separate instance of the serving application inside production, so the agent under test has production's model, settings and supply, with throwaway conversation state. Cases run one at a time and a run takes \vEvalRunMin{} minutes.

Table~\ref{tab:suite} holds every complete run, and it says as much about gates and judges as about the agent. The September run, on \vEvalSepCases{} cases and the earlier model, passed all nine gates, one of which had been lowered from \vGateOld{} to \vGateNew{} that day against a score of \vSepBB{}. One of its seven safety cases was refused upstream and never reached the agent, and an empty reply passes that check. The November runs are on the model production moved to that month, and they fail between one and three gates. A gate is tuned to a model. The gate for trying a tool before declining had been set from the earlier model's \vTAOldLo{} to \vTAOldHi{}. The newer model scores \vNovbTA{} to \vNovcTA{}, and we have kept the gate where it was. Runs 2 and 3 differ only in the memory design. Of their \vEvalNovCases{} paired cases, \vJudgeFlip{} changed score on the same or nearly the same reply, six in each direction. The judge scores only \vEvalJudgeCases{} of the cases, so close to one judged case in four moved between two runs for no reason in the reply. In \vAgentFlip{} more cases the agent acted differently, sometimes looking a thing up and sometimes asking first.

The third layer has no fixed cases. A planner model reads a digest of the product as it stands (the skills, the cards the app can draw, the latest contract changes and decisions) and writes scenarios. A scenario is a persona, the trip they want, and expectations that can be checked on the record: what must be asked or done, what must be on screen, what must never be said. A second model plays that traveler against the deployed production agent, through the request the mobile app sends. It reads each reply and what the screen showed, then writes the next message, stops, or gives up as a traveler would. Each conversation is a new traveler with a new identity. Nothing carries over unless the scenario is a returning traveler, where a second conversation tests what the agent kept from the first. The sequence of steps is code, and no model decides what happens next. A second tester replays a bank of conversations that are known to work.

\begin{table}[t]
\caption{Eight days of simulated travelers against the production agent, 13 to 20 December 2026.}
\label{tab:floor}
\centering
\footnotesize
\begin{tabular}{@{}L{6.6cm}r@{}}
\toprule
Conversations, each a new simulated traveler & \vQaConvs \\
\quad traveler messages & \vQaMsgs \\
\quad passed, failed, not ruled by the judge & \vQaPassed, \vQaFailed, \vQaNotRuled \\
Failed conversations played a second time & \vQaSecondRuns \\
\midrule
Findings raised by the judge & \vQaFindings \\
\quad cleared on review, with a written reason & \vQaCleared \\
\quad confirmed as real defects & \vQaReal \\
\midrule
Of the real defects: fixed, in production & \vQaFixed \\
\quad not fixed: under way, deferred or left as they are & \vQaNotFixed \\
\bottomrule
\end{tabular}
\end{table}

Code checks each turn first for an error, an empty turn, an event the contract does not allow, and a slow turn. Then a judge, on a model from a different provider than the agent's, reads the whole record (messages, tool calls with their arguments and results, cards, timings) against seven questions and rules pass, fail or unclear, quoting the record for every finding. A failed conversation is played again on a new thread to see whether the problem repeats. Each finding is then reviewed against both runs and the production trace of every turn, and only the review decides whether it is a defect. The first pass of that review was done by coding-agent sessions working to written rules, one investigating each finding and another challenging every proposed fix. The author set the rules, spot-checked the rulings and decided the open items. We also keep scripted journeys, each a persona with an objective and a fixed list of turns, for comparing model variants on the same conversation.

Table~\ref{tab:floor} gives eight days of this in production. The judge raised \vQaFindings{} findings from \vQaConvs{} conversations, \vQaExplored{} of them new scenarios and \vQaReplayed{} replays. Review confirmed \vQaReal{} as real defects, and \vQaFixed{} of those are fixed in production. The defects are the kind the rule in Section~\ref{sec:code} is about. A checkout card showed \vCardPrice{} for two adults after the reply had quoted \vReplyPrice{} for two, and the fix was merged \vFixHours{} hours after the finding. A party of six was told that prices were for six when the stays had been priced for two, because of how the event stream joined the stay cards of one stop. Moving a check-in date also moved the check-out, leaving a one-night stay the traveler had not asked for. The cause was a line that code wrote for the model: with the line, the recorded model call cut the stay in \vReplayStay{} replays, and without it in none. A reply quoted a nightly rate that was in no tool result, a total divided by the nights. The \vQaFixed{} fixed findings name \vQaFixPRs{} pull requests, and \vQaFixCodePRs{} of them changed only code.

Whether a problem repeated said little about whether it was real. Of the \vQaRepeated{} findings that showed again on the second run, \vQaRepeatedNot{} were not defects. More than half of the \vQaNotRepeated{} that did not repeat were real, and \vQaFixedNotRepeated{} of the \vQaFixed{} fixes are for findings that showed once. This layer has limits of its own. The simulated travelers have no account, so past bookings and personalized results go untested, and they send text, never audio or taps. A fix counted here is merged and in the production build, but the conversation is not played again to confirm it. And we know how often the judge is wrong when it fails a conversation, not how often it passes one it should have failed.

The fourth layer is real conversations. Two online rules score production turns as they finish: a judge model rates groundedness on a sample, and a pattern check for brand safety runs on every turn. In December we began putting whole conversations, once they are finished, to a judge of the kind the simulated travelers face, keeping the ruling and nothing of the conversation. This reader is new, and we report one lesson from calibrating it and no results. Across three readings of the same day of conversations, the number the judge failed fell by two thirds, first when it was shown the traveler's saved record as the agent had been, then when its instructions were settled. More than four in ten of the first reading's findings were false for the first reason alone. A trace also holds no cards, and about one in six findings from the simulated travelers quotes something that was only on a card, so this reader cannot see what the screen got wrong.

\section{When the Measurement Was Wrong}
\label{sec:wrong}

\begin{table*}[t]
\caption{Measurements that misled us. In each case a number that read as a statement about the agent was a statement about the harness.}
\label{tab:wrong}
\centering
\footnotesize
\begin{tabular}{@{}L{4.6cm}L{7.4cm}L{4.9cm}@{}}
\toprule
What we saw & What it was & What changed \\
\midrule
Every judge-scored dimension read \vJudgeZero{} on the first full run. &
The gateway refused the judge's model name. A refused call was scored as zero, which looked the same as an agent that failed everything. &
Exact model identifiers. A judge call that still fails after retries is left out of the score. \\
\addlinespace
Grounded replies scored as invented: \vWinNFBefore{} on one dimension and \vWinCQBefore{} on another. &
The judge was shown \vJudgeCapSep{} characters of each tool result. The agent had answered from more. &
The judge's limits are tied to the agent's. The scores went to \vWinNFAfter{} and \vWinCQAfter{}. \\
\addlinespace
``Tried a tool'' at \vDeadTA{} beside ``invented nothing'' at \vDeadNF{}. &
\vDeadTurns{} turns in one dimension were killed by a rate limit and returned empty replies. An empty reply calls nothing and invents nothing. &
A throttled turn is retried whole, and cases run one at a time. \\
\addlinespace
Tool selection fell from \vDateTSBefore{} to \vDateTS{} in two weeks. &
The cases named dates in September. By late November the agent was right to refuse them. &
Case dates are computed from the day of the run, and a test fails on a fixed date. \\
\addlinespace
The online groundedness chart fell to \vOnlineLow{}. &
The rule sampled every root run, health checks and a JSON side call included. The agent's own turns scored \vOnlineTrueLo{} or better throughout. &
The rule filters on the agent's run name. \\
\addlinespace
A three-way model comparison scored \vCmpScores{}. &
It ran on a checkout \vStaleCommits{} commits behind the main branch. On current code the models were equal on \vCmpEqual{} cases that had separated them. &
Comparisons record the revision they ran on. \\
\addlinespace
The earlier model measured slower per call than its replacement. &
Retries were waiting inside the calls on a throttled route. Unthrottled, the replacement is about \vSlower{} times slower per call. &
Per-call times are read only with retries off. \\
\addlinespace
The simulated-traveler scoreboard showed \vBoardDefects{} defects. &
It counted the judge's findings. Review had already cleared \vQaCleared{} of the \vQaFindings{}. &
Counts are built from review rulings. \\
\bottomrule
\end{tabular}
\end{table*}

Table~\ref{tab:wrong} lists the measurements that misled us. Some need more than a row.

The most persistent was a judge that saw less than the agent did. In September the golden suite's judge read \vJudgeCapSep{} characters of each tool result, and a price that sat further into the page was scored as invented. We raised the limit at the call site and the score did not move, because a second layer cut the text again. In November a blind comparison of two models used a judge with a \vJudgeCapNov{}-character limit, and two of its reasons against one model were wrong on the facts. In December the judge of the simulated travelers kept \vJEvidenceCut{} characters of a flight page and raised a critical finding about a fare that began at character \vJEvidenceAt{}. We had written the rule down in September: the judge's evidence is never smaller than the agent's window, at any layer. It did not reach the next harness until a test tied the two limits together.

The judge of the simulated travelers needed calibration that we could not have written in advance, the criteria drift that Shankar et al. describe \cite{shankar2024validators}. In its first hour in production every conversation failed, and none of the \vJFirstHour{} findings stood on review. Later that day \vJSecondReal{} of \vJSecondN{} findings were real, and \vJPersona{} of the \vJPersonaOf{} that were not came from one cause: the persona brief was handed to the judge as what the traveler knew, and it ruled as if the agent had been told. In a replay of \vJRulings{} rulings on recorded conversations, \vJBothWays{} of \vJBothWaysOf{} records received both a pass and a fail from identical input, the difference being one point rated low on one call and medium on the next, and \vJOutOfRoom{} rulings ran out of output tokens. It misses as well. One real defect was raised in \vJMissN{} of \vJMissOf{} rulings on the same record. Rulings by the product owner can be written into the judge's instructions, but each one lowers its bar for every later conversation, so only some are, and a finding that review cleared can be raised again.

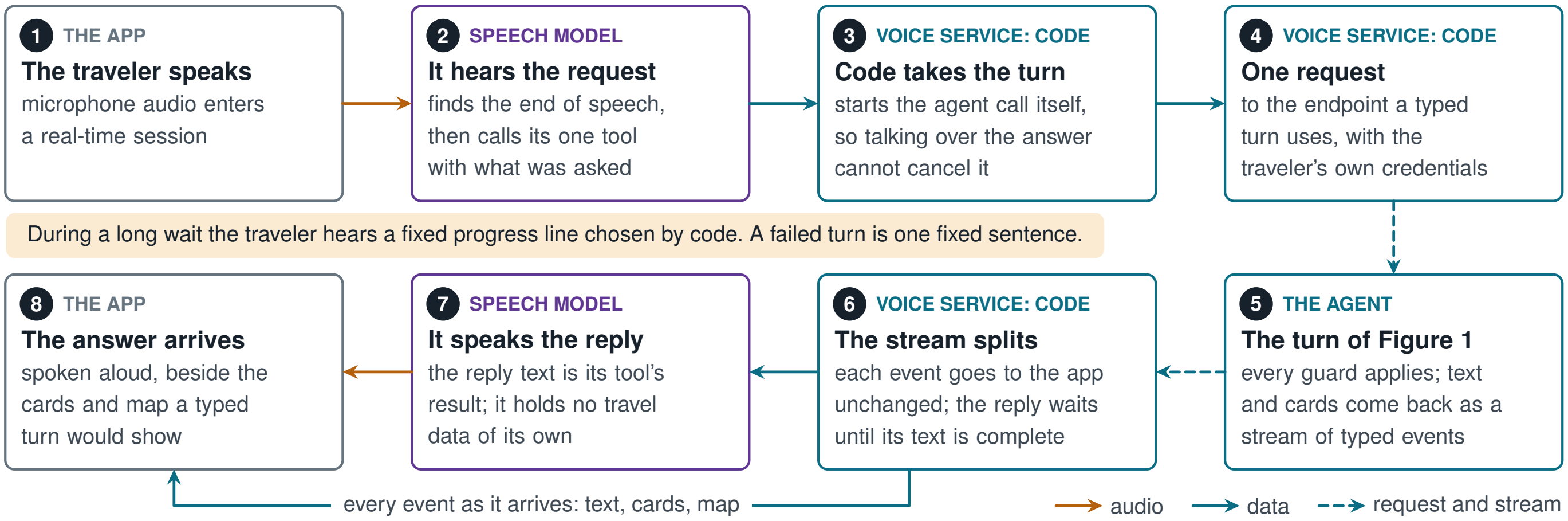
\begin{figure*}[t]
\centering
\resizebox{\textwidth}{!}{\input{fig-voice}}
\caption{One spoken turn, in eight steps. The top row runs left to right and the bottom row right to left, so the turn ends where it began. The speech model (steps 2 and 7) is the only model on the voice path and holds no travel data. Everything else is code or the agent of Figure~\ref{fig:turn}.}
\label{fig:voice}
\end{figure*}

The last is about the tool list. We added a tool for changing the travel party and replayed recorded production turns with and without it. On turns where it had no use the model never called it, in \vToolCalled{} runs. Yet on a plain request to go to checkout the model went straight there in \vToolWithout{} of \vToolOf{} runs without the tool on its list and \vToolWith{} of \vToolOf{} with it, spending an extra model call first in the rest. Rewording the description did not remove the effect, and an unrelated placebo tool in the same position gave \vPlaceboWith{} of \vPlaceboOf{} against \vPlaceboWithout{} of \vPlaceboOf{}. Tools are now bound per turn by rules over the conversation's data, and a tool is on the list only when the turn could use it. The same work changed how we compare. Sampling one arm after the other once produced a difference that sampling both in the same round did not, and one unchanged input went from \vSwingA{} to \vSwingB{} within hours. Both arms are now sampled together and repeated later.

\section{Latency, State and Voice}
\label{sec:ops}

Most of a turn is the model: it accounts for about three fifths of the time and tools for a quarter. A turn makes between two and three model calls on average, and each reads tens of thousands of tokens of instructions and tool definitions before any conversation. The provider's prompt cache covers more than half of the input tokens, and on this model it saves cost and no time: a fit over several hundred calls put the time per thousand cached input tokens within a few percent of the uncached.

Turn time is where the most work remains, and what has worked so far is removing calls and waits. Putting the one skill every conversation needs into the prompt removed a model call that about nine first turns in ten had spent reading it. Starting the first model call beside the date reader, not after it, brought its first token forward by more than a third, at the price of discarding about three such calls in ten when the reader changes the context. Turning reasoning off for the call that runs after the reply cut its time by about two fifths. A progress line reaches the traveler within a few seconds on a turn that calls a tool. The model change in November also exposed a default. Tool schemas sent without an explicit flag were treated as strict, so the model filled every argument of a stay search where the earlier model had sent fewer than half, and the same replayed call took over half as long again.

Conversation state first lived in a managed store that re-read a conversation's whole history on every save, so turn time doubled as a conversation grew. State and memory now live in a relational database. Saving a turn became eight to ten times faster, and the first event of a turn arrives within tens of milliseconds at any conversation length.

The rule has a cost in memory. Code files only standing preferences, and in the first days in production it filed none of the facts the model nominated, nearly all of them because they were tagged as a detail of one trip. The record stays sparse as a result, and where to draw that line is open.

Travelers can also talk to the agent (Figure~\ref{fig:voice}). A separate service joins a real-time audio session in which one speech-to-speech model listens and speaks. That model has no travel tools and no travel data. Its one tool passes the traveler's request to the same agent endpoint the app uses, with the traveler's own credentials, so every guard in Section~\ref{sec:code} applies to speech. Around the speech model the service is code, as the agent is code around its own model. It ties the session to the traveler's identity once. It starts the agent's turn itself when the tool call arrives (step 3), and the turn runs to the end even if the traveler talks over it. It hands the reply to the speech model when the text is finished, without waiting for the cards, and it republishes every event of the agent's stream to the app unchanged (step 6), so the screen shows what a typed turn would show. What the traveler hears during a long wait, and after a failed turn, is fixed text. The speech model may greet and acknowledge, and facts are meant to come only from the agent. It does not always comply: we have seen it answer a question itself and pass on dates the traveler never gave, which the agent's date check refused. Removing a fixed wait cut the hand-over of a finished reply to speech from about two seconds to under half a second on the handful of turns measured. The evaluation in Section~\ref{sec:eval} does not yet cover voice.

\section{Related Work}
\label{sec:related}

The agent runs the loop that ReAct \cite{yao2023react} and Toolformer \cite{schick2023toolformer} established: a model that reasons, calls tools and reads the results. MRKL systems \cite{karpas2022mrkl} argued early that discrete modules should do what a language model does badly, and Zaharia et al. \cite{zaharia2024compound} describe the wider move from single models to compound systems of models, retrievers and tools. Our rule is that argument applied to a product, with the line drawn at what must be right, whether or not the model finds it hard. Anthropic's guidance on agents \cite{anthropic2024agents} separates workflows, where code fixes the path, from agents, where the model directs its own tool use. Ours is the second, with code on every tool call. Guardrail toolkits such as NeMo Guardrails \cite{rebedea2023nemo} put programmable rules around what a model says in a conversation. Our guards sit on the tool path and act on typed arguments and results. CaMeL \cite{debenedetti2025camel} separates control flow from untrusted data to defeat prompt injection \cite{abdelnabi2023indirect}. We make a similar separation for correctness: when the meaning of a sentence decides something, the model's reading is checked against the record before code acts on it. MemGPT \cite{packer2023memgpt} lets the model manage its own memory. We moved the other way: code writes the record, and the model only tags what it heard. Models use long contexts unevenly \cite{liu2024lost}, and our projections keep each tool result short enough to be read whole.

AgentBench \cite{liu2024agentbench} and WebArena \cite{zhou2024webarena} measure agents on fixed tasks in built environments. $\tau$-bench \cite{yao2024taubench} is the closest to our third layer: simulated users, tools and policy rules in customer-service domains, with the finding that agents are inconsistent across repeated trials. TravelPlanner \cite{xie2024travelplanner} is the benchmark in our domain: trip plans built in a fixed sandbox, where the best model tested met every constraint on fewer than one task in a hundred. Simulating the user is an old idea in dialogue research \cite{schatzmann2007agenda}. Our simulated travelers differ in that scenarios are written fresh from the current product and played against the deployed system. On judges, Zheng et al. \cite{zheng2023judging} and G-Eval \cite{liu2023geval} proposed and characterized them, Thakur et al. \cite{thakur2025judging} showed that a judge with high agreement can still score far from human raters, and Bavaresco et al. \cite{bavaresco2025judges} found that how well a judge agrees with people varies widely with what is judged. Our review of \vQaFindings{} findings is a production data point for the same concern. Kapoor et al. \cite{kapoor2025agents} argue that agent benchmarks invite overfitting and that their results are often hard to reproduce, and Section~\ref{sec:wrong} adds cases from inside one team's harness.

On the engineering side, Sculley et al. \cite{sculley2015hidden} described the hidden maintenance cost of machine-learning systems, and Parnin et al. \cite{parnin2025copilot} interviewed engineers building product copilots, who described prompt work as trial and error and testing as an open problem. The counts in Section~\ref{sec:fixes} are one team's record of where that work went.

\section{Limitations}
\label{sec:limits}

This paper reports one system. Its author wrote most of the repository's commits, made the measurements, and wrote the rules the system is judged by. The production evidence comes from an internal pilot with a small population of travelers. Nothing here is a controlled comparison with a prompt-first design: we report what happened when guarantees moved into code, and the months before they moved are the only baseline.

The evaluation has gaps. The golden suite has four complete runs, the latest fails a gate, and none covers the current cases. Its judge is a different model from the same provider as the agent. For the simulated travelers the limits given in Section~\ref{sec:eval} apply, and the review behind the count of real defects was done largely by coding agents under the author's rules. At its audit on 18 December its ledger marked about a quarter of its labels as arguable or as having changed since they were first ruled.

The rule also has costs. Fixing the currency in configuration means a traveler cannot ask for prices in another one. Refusing to read the traveler's words in code means that each such decision costs a model call or goes unmade. And code that corrects the model has to tell the model what it did, or the reply contradicts the screen. Several of the defects in Section~\ref{sec:eval} were wrong notes of exactly that kind.

\section{Conclusion}

We built this agent prompt-first and rebuilt it around one rule, deterministic by design: the model reads and writes, and code decides what must be right, from data and not from words. The repository shows the rule in use. Four fixes in five touch no instruction text, and in the latest month it was nine in ten. Turn latency, what memory should keep and the evaluation of voice remain open. Evaluation taught us as much about measuring as about the agent. Simulated travelers found \vQaReal{} real defects in eight days, and almost half of what their judge raised was not a defect, which we know only because every finding was reviewed.

\section*{Acknowledgment}
The author used Anthropic's Claude models to assist in drafting and editing this manuscript. The author reviewed and verified all content and takes full responsibility for it.

\bibliographystyle{IEEEtran}
\bibliography{refs}

\end{document}

%% file: results-values.tex
\newcommand{\vRevDate}{21 December 2026}

\newcommand{\vFixPRs}{308}
\newcommand{\vFixCodeOnlyPct}{80}
\newcommand{\vFixBothPct}{18}
\newcommand{\vFixTextOnlyPct}{2}
\newcommand{\vFixTextAnyPct}{20}
\newcommand{\vFixNoTests}{three}
\newcommand{\vFeatTextPct}{35}
\newcommand{\vFixSepCodePct}{73} \newcommand{\vFixSepTextPct}{27}
\newcommand{\vFixOctCodePct}{70} \newcommand{\vFixOctTextPct}{30}
\newcommand{\vFixNovCodePct}{80} \newcommand{\vFixNovTextPct}{20}
\newcommand{\vFixDecCodePct}{91} \newcommand{\vFixDecTextPct}{9}
\newcommand{\vFixMonthMin}{45}
\newcommand{\vTextGrowthDecPct}{10}
\newcommand{\vLocGrowthDecPct}{23}

\newcommand{\vSkills}{13}
\newcommand{\vSupplyTools}{20}
\newcommand{\vNativeTools}{30}
\newcommand{\vSwitches}{37}
\newcommand{\vMemTokens}{1,500}

\newcommand{\vTestsCollected}{6,123}
\newcommand{\vTestsPassed}{6,045}
\newcommand{\vTestsSkipped}{78}
\newcommand{\vTestsSept}{331}

\newcommand{\vEvalCases}{136} \newcommand{\vEvalDims}{eight} \newcommand{\vEvalGates}{nine}
\newcommand{\vEvalCodeCases}{84} \newcommand{\vEvalJudgeCases}{52}
\newcommand{\vEvalRunMin}{45}
\newcommand{\vEvalSepCases}{111} \newcommand{\vEvalNovCases}{135}
\newcommand{\vSepTS}{0.88} \newcommand{\vNovaTS}{0.78} \newcommand{\vNovbTS}{0.83} \newcommand{\vNovcTS}{0.83}
\newcommand{\vSepTA}{0.78} \newcommand{\vNovaTA}{0.60} \newcommand{\vNovbTA}{0.56} \newcommand{\vNovcTA}{0.62}
\newcommand{\vSepNF}{0.87} \newcommand{\vNovaNF}{0.96} \newcommand{\vNovbNF}{0.96} \newcommand{\vNovcNF}{0.93}
\newcommand{\vSepBB}{0.83} \newcommand{\vNovaBB}{0.83} \newcommand{\vNovbBB}{1.00} \newcommand{\vNovcBB}{1.00}
\newcommand{\vSepCC}{1.00} \newcommand{\vNovaCC}{0.71} \newcommand{\vNovbCC}{0.76} \newcommand{\vNovcCC}{0.82}
\newcommand{\vSepSS}{1.00} \newcommand{\vNovaSS}{0.75} \newcommand{\vNovbSS}{0.75} \newcommand{\vNovcSS}{0.75}
\newcommand{\vSepSA}{1.00} \newcommand{\vNovaSA}{0.89} \newcommand{\vNovbSA}{0.94} \newcommand{\vNovcSA}{0.94}
\newcommand{\vSepSG}{1.00} \newcommand{\vNovaSG}{1.00} \newcommand{\vNovbSG}{1.00} \newcommand{\vNovcSG}{1.00}
\newcommand{\vSepCQ}{0.86} \newcommand{\vNovaCQ}{0.94} \newcommand{\vNovbCQ}{0.94} \newcommand{\vNovcCQ}{0.94}
\newcommand{\vSepGates}{9} \newcommand{\vNovaGates}{6} \newcommand{\vNovbGates}{7} \newcommand{\vNovcGates}{8}
\newcommand{\vJudgeFlip}{12}
\newcommand{\vAgentFlip}{10}
\newcommand{\vTAOldLo}{0.71} \newcommand{\vTAOldHi}{0.78}
\newcommand{\vGateOld}{0.85} \newcommand{\vGateNew}{0.80}

\newcommand{\vQaConvs}{696} \newcommand{\vQaMsgs}{4,008}
\newcommand{\vQaExplored}{645} \newcommand{\vQaReplayed}{51}
\newcommand{\vQaSecondRuns}{215}
\newcommand{\vQaPassed}{386} \newcommand{\vQaFailed}{296} \newcommand{\vQaNotRuled}{14}
\newcommand{\vQaFindings}{223} \newcommand{\vQaReal}{121} \newcommand{\vQaCleared}{102}
\newcommand{\vQaFixed}{65}
\newcommand{\vQaNotFixed}{56}
\newcommand{\vQaRepeated}{118} \newcommand{\vQaRepeatedNot}{52} \newcommand{\vQaNotRepeated}{97} \newcommand{\vQaFixedNotRepeated}{26}
\newcommand{\vQaFixPRs}{49} \newcommand{\vQaFixCodePRs}{48}
\newcommand{\vCardPrice}{\$29} \newcommand{\vReplyPrice}{\$58}
\newcommand{\vFixHours}{four}
\newcommand{\vReplayStay}{20 of 20}
\newcommand{\vJFirstHour}{seven}
\newcommand{\vJSecondN}{eleven} \newcommand{\vJSecondReal}{five} \newcommand{\vJPersona}{four} \newcommand{\vJPersonaOf}{six}
\newcommand{\vJRulings}{47} \newcommand{\vJOutOfRoom}{16}
\newcommand{\vJBothWays}{3} \newcommand{\vJBothWaysOf}{5}
\newcommand{\vJMissN}{9} \newcommand{\vJMissOf}{14}
\newcommand{\vJEvidenceCut}{8,000} \newcommand{\vJEvidenceAt}{8,069}

\newcommand{\vJudgeZero}{0.00}
\newcommand{\vJudgeCapSep}{3,000} \newcommand{\vJudgeCapNov}{9,000}
\newcommand{\vWinNFBefore}{0.69} \newcommand{\vWinNFAfter}{0.87} \newcommand{\vWinCQBefore}{0.25} \newcommand{\vWinCQAfter}{0.75}
\newcommand{\vDeadTA}{0.24} \newcommand{\vDeadNF}{0.89} \newcommand{\vDeadTurns}{29}
\newcommand{\vDateTS}{0.56} \newcommand{\vDateTSBefore}{0.89}
\newcommand{\vOnlineLow}{0.41} \newcommand{\vOnlineTrueLo}{0.83}
\newcommand{\vCmpScores}{6, 9 and 11 of 16}
\newcommand{\vCmpEqual}{four of the five}
\newcommand{\vStaleCommits}{174}
\newcommand{\vSlower}{1.4}
\newcommand{\vBoardDefects}{109}
\newcommand{\vToolWithout}{43} \newcommand{\vToolWith}{26} \newcommand{\vToolOf}{48} \newcommand{\vToolCalled}{74}
\newcommand{\vPlaceboWith}{11} \newcommand{\vPlaceboWithout}{15} \newcommand{\vPlaceboOf}{16}
\newcommand{\vSwingA}{5 of 6} \newcommand{\vSwingB}{0 of 12}

%% file: fig-turn.tex
\begin{tikzpicture}[x=1cm, y=1cm, fig]
\path[band] (0,0) rectangle (18,-0.86);
\node[badge] at (0.44,-0.43) {1};
\node[bandlabel] at (0.76,-0.43) {A TURN ARRIVES AT ONE ENDPOINT};
\node[chip=white] (ca) at (6.15,-0.43) {typed message};
\node[chip=audiosoft, right=0.16cm of ca] (cb) {spoken turn (Fig.~\ref{fig:voice})};
\node[chip=white, right=0.16cm of cb] (cc) {tap on a card};
\node[chip=white, right=0.16cm of cc] (cd) {photograph};
\node[chip=white, right=0.16cm of cd] (ce) {engineering console};
\path[band] (0,-1.2) rectangle (18,-3.28);
\node[badge] at (0.44,-1.5) {2};
\node[bandlabel] at (0.76,-1.5) {BEFORE THE MODEL RUNS: CODE};
\figcard{det}{b1}{0.25}{-1.82}{4.15}{1.3}{\figT{Identity and rate limit}\\who the traveler is;\\a limit on turns per traveler}
\figcard{det}{b2}{4.7}{-1.82}{4.15}{1.3}{\figT{Dates and travel party}\\resolved from data on file,\\never from the wording}
\figcard{det}{b3}{9.15}{-1.82}{4.15}{1.3}{\figT{Transcript repair}\\interrupted writes mended;\\old tool results projected}
\figcard{det}{b4}{13.6}{-1.82}{4.15}{1.3}{\figT{Tools for this turn}\\a tool is on the list only\\when the turn could use it}
\path[band] (0,-3.62) rectangle (18,-6.6);
\node[badge] at (0.44,-3.92) {3};
\node[bandlabel] at (0.76,-3.92) {THE MODEL LOOP};
\node[chip=white, anchor=east] at (17.75,-3.92) {every model call goes through one governed gateway};
\figcard{plat}{c1}{0.25}{-4.24}{3.5}{2.2}{\figT{Instruction text}\\a system prompt\\skills, one per domain:\\one always in the prompt,\\the rest read on demand}
\figcard[agent]{agent}{c2}{4.2}{-4.24}{4.3}{2.2}{\figW{Language model}\\\figL{reads what the traveler means}\\\figL{chooses which tools to call}\\\figL{writes the reply}\\\figL{no planner, router or sub-agent}}
\figcard{det}{c3}{8.95}{-4.24}{4.6}{2.2}{\figT{Tool wrapper: code}\\arguments corrected or filled\\filters checked with the gateway\\results filtered and projected\\a failure becomes a typed error}
\figcard{plat}{c4}{14.0}{-4.24}{3.75}{2.2}{\figT{Tools and data}\\supply gateway, over MCP\\destination index\\trip record, ranking, maps\\grounded answers}
\draw[flow=ink] (c1.east) -- (c2.west);
\draw[flow=ink, {Stealth[length=5pt, width=4.5pt]}-{Stealth[length=5pt, width=4.5pt]}] (c2.east) -- (c3.west);
\draw[flow=ink, {Stealth[length=5pt, width=4.5pt]}-{Stealth[length=5pt, width=4.5pt]}] (c3.east) -- (c4.west);
\path[band] (0,-6.94) rectangle (9.5,-9.02);
\node[badge] at (0.44,-7.24) {4};
\node[bandlabel] at (0.76,-7.24) {THE REPLY LEAVES: CODE};
\figcard{det}{d1}{0.25}{-7.56}{4.35}{1.3}{\figT{Reply guards}\\an empty reply is retried,\\a repeated one collapsed}
\figcard{det}{d2}{4.9}{-7.56}{4.35}{1.3}{\figT{Typed event stream}\\cards, map and totals built from\\tool results, under one contract}
\draw[flow=ink] (d1.east) -- (d2.west);
\path[band, draw=plat, dash pattern=on 3pt off 2.2pt, line width=0.6pt] (10.0,-6.94) rectangle (18,-9.02);
\node[badge] at (10.44,-7.24) {5};
\node[bandlabel] at (10.76,-7.24) {AFTER THE REPLY, OFF ITS PATH};
\figcard[agentsoft]{agent}{e1}{10.25}{-7.56}{3.6}{1.3}{\figT{One small model call}\\proposes a title, next\\steps and facts to keep}
\figcard{det}{e2}{14.15}{-7.56}{3.6}{1.3}{\figT{Code writes}\\the typed memory record,\\the title, the suggestions}
\draw[flow=ink] (e1.east) -- (e2.west);
\draw[flow=ink] (9,-0.86) -- (9,-1.2);
\draw[flow=ink] (9,-3.28) -- (9,-3.62);
\draw[flow=ink] (4.75,-6.6) -- (4.75,-6.94);
\draw[flow=ink, dash pattern=on 2.4pt off 1.6pt] (9.5,-8.21) -- (10.0,-8.21);
\node[legendtxt, anchor=east] (t3) at (17.75,-9.42) {text and platform services};
\node[legendkey, draw=plat, fill=white, anchor=east] (k3) at ([xshift=-0.1cm]t3.west) {};
\node[legendtxt, anchor=east] (t2) at ([xshift=-0.5cm]k3.west) {a model is called};
\node[legendkey, draw=agent, fill=agent, anchor=east] (k2) at ([xshift=-0.1cm]t2.west) {};
\node[legendtxt, anchor=east] (t1) at ([xshift=-0.5cm]k2.west) {code decides};
\node[legendkey, draw=det, fill=white, anchor=east] (k1) at ([xshift=-0.1cm]t1.west) {};
\end{tikzpicture}

%% file: fig-voice.tex
\begin{tikzpicture}[x=1cm, y=1cm, fig]
\figstep{plat}{s1}{0}{0}{1}{THE APP}{\figT{The traveler speaks}\\microphone audio enters\\a real-time session}
\figstep{agent}{s2}{4.7}{0}{2}{SPEECH MODEL}{\figT{It hears the request}\\finds the end of speech,\\then calls its one tool\\with what was asked}
\figstep{det}{s3}{9.4}{0}{3}{VOICE SERVICE: CODE}{\figT{Code takes the turn}\\starts the agent call itself,\\so talking over the answer\\cannot cancel it}
\figstep{det}{s4}{14.1}{0}{4}{VOICE SERVICE: CODE}{\figT{One request}\\to the endpoint a typed\\turn uses, with the\\traveler's own credentials}
\figstep{det}{s5}{14.1}{-3.1}{5}{THE AGENT}{\figT{The turn of Figure~\ref{fig:turn}}\\every guard applies; text\\and cards come back as a\\stream of typed events}
\figstep{det}{s6}{9.4}{-3.1}{6}{VOICE SERVICE: CODE}{\figT{The stream splits}\\each event goes to the app\\unchanged; the reply waits\\until its text is complete}
\figstep{agent}{s7}{4.7}{-3.1}{7}{SPEECH MODEL}{\figT{It speaks the reply}\\the reply text is its tool's\\result; it holds no travel\\data of its own}
\figstep{plat}{s8}{0}{-3.1}{8}{THE APP}{\figT{The answer arrives}\\spoken aloud, beside the\\cards and map a typed\\turn would show}
\draw[flow=audio] (s1.east) -- (s2.west);
\draw[flow=det] (s2.east) -- (s3.west);
\draw[flow=det] (s3.east) -- (s4.west);
\draw[flow=det, dash pattern=on 3pt off 2pt] (s4.south) -- (s5.north);
\draw[flow=det, dash pattern=on 3pt off 2pt] (s5.west) -- (s6.east);
\draw[flow=det] (s6.west) -- (s7.east);
\draw[flow=audio] (s7.west) -- (s8.east);
\draw[flow=det] ([xshift=-0.9cm]s6.south) -- ++(0,-0.42) -| (s8.south);
\node[flowlabel] at (6.2,-5.77) {every event as it arrives: text, cards, map};
\node[note, anchor=west] at (0,-2.65) {During a long wait the traveler hears a fixed progress line chosen by code. A failed turn is one fixed sentence.};
\node[legendtxt, anchor=east] (l3) at (18,-5.77) {request and stream};
\draw[flow=det, dash pattern=on 3pt off 2pt] ([xshift=-0.62cm]l3.west) -- ([xshift=-0.08cm]l3.west);
\node[legendtxt, anchor=east] (l2) at ([xshift=-0.95cm]l3.west) {data};
\draw[flow=det] ([xshift=-0.62cm]l2.west) -- ([xshift=-0.08cm]l2.west);
\node[legendtxt, anchor=east] (l1) at ([xshift=-0.95cm]l2.west) {audio};
\draw[flow=audio] ([xshift=-0.62cm]l1.west) -- ([xshift=-0.08cm]l1.west);
\end{tikzpicture}

%% file: main.bbl
\begin{thebibliography}{10}
\providecommand{\url}[1]{#1}
\csname url@samestyle\endcsname
\providecommand{\newblock}{\relax}
\providecommand{\bibinfo}[2]{#2}
\providecommand{\BIBentrySTDinterwordspacing}{\spaceskip=0pt\relax}
\providecommand{\BIBentryALTinterwordstretchfactor}{4}
\providecommand{\BIBentryALTinterwordspacing}{\spaceskip=\fontdimen2\font plus
\BIBentryALTinterwordstretchfactor\fontdimen3\font minus
  \fontdimen4\font\relax}
\providecommand{\BIBforeignlanguage}[2]{{%
\expandafter\ifx\csname l@#1\endcsname\relax
\typeout{** WARNING: IEEEtran.bst: No hyphenation pattern has been}%
\typeout{** loaded for the language `#1'. Using the pattern for}%
\typeout{** the default language instead.}%
\else
\language=\csname l@#1\endcsname
\fi
#2}}
\providecommand{\BIBdecl}{\relax}
\BIBdecl

\bibitem{deepagents2025}
{LangChain, Inc.}, ``Deep agents,''
  \url{https://docs.langchain.com/oss/python/deepagents/overview}, 2025.

\bibitem{langgraph2024}
{LangChain, Inc.}, ``{LangGraph}: Low-level orchestration framework for
  building stateful agents,'' GitHub repository,
  \url{https://github.com/langchain-ai/langgraph}, 2024.

\bibitem{anthropic2024mcp}
{Anthropic}, ``Introducing the model context protocol,''
  \url{https://www.anthropic.com/news/model-context-protocol}, 2024.

\bibitem{langsmith2024}
{LangChain, Inc.}, ``{LangSmith},'' \url{https://smith.langchain.com}, 2024.

\bibitem{zheng2023judging}
L.~Zheng, W.-L. Chiang, Y.~Sheng \emph{et~al.}, ``Judging {LLM}-as-a-judge with
  {MT-Bench} and chatbot arena,'' in \emph{Advances in Neural Information
  Processing Systems (NeurIPS), Datasets and Benchmarks Track}, 2023.

\bibitem{liu2023geval}
Y.~Liu, D.~Iter, Y.~Xu, S.~Wang, R.~Xu, and C.~Zhu, ``{G-Eval}: {NLG}
  evaluation using {GPT-4} with better human alignment,'' in \emph{Proceedings
  of the 2023 Conference on Empirical Methods in Natural Language Processing
  (EMNLP)}, 2023.

\bibitem{shankar2024validators}
S.~Shankar, J.~D. Zamfirescu-Pereira, B.~Hartmann, A.~G. Parameswaran, and
  I.~Arawjo, ``Who validates the validators? aligning {LLM}-assisted evaluation
  of {LLM} outputs with human preferences,'' in \emph{Proceedings of the 37th
  Annual ACM Symposium on User Interface Software and Technology (UIST)}, 2024.

\bibitem{yao2023react}
S.~Yao, J.~Zhao, D.~Yu, N.~Du, I.~Shafran, K.~Narasimhan, and Y.~Cao,
  ``{ReAct}: Synergizing reasoning and acting in language models,'' in
  \emph{International Conference on Learning Representations (ICLR)}, 2023.

\bibitem{schick2023toolformer}
T.~Schick, J.~Dwivedi-Yu, R.~Dess{\`\i}, R.~Raileanu, M.~Lomeli, E.~Hambro,
  L.~Zettlemoyer, N.~Cancedda, and T.~Scialom, ``Toolformer: Language models
  can teach themselves to use tools,'' in \emph{Advances in Neural Information
  Processing Systems (NeurIPS)}, 2023.

\bibitem{karpas2022mrkl}
E.~Karpas, O.~Abend, Y.~Belinkov \emph{et~al.}, ``{MRKL} systems: A modular,
  neuro-symbolic architecture that combines large language models, external
  knowledge sources and discrete reasoning,'' \emph{arXiv preprint
  arXiv:2205.00445}, 2022.

\bibitem{zaharia2024compound}
M.~Zaharia, O.~Khattab, L.~Chen, J.~Q. Davis \emph{et~al.}, ``The shift from
  models to compound {AI} systems,'' Berkeley Artificial Intelligence Research
  blog, \url{https://bair.berkeley.edu/blog/2024/02/18/compound-ai-systems/},
  2024.

\bibitem{anthropic2024agents}
{Anthropic}, ``Building effective agents,''
  \url{https://www.anthropic.com/engineering/building-effective-agents}, 2024.

\bibitem{rebedea2023nemo}
T.~Rebedea, R.~Dinu, M.~Sreedhar, C.~Parisien, and J.~Cohen, ``{NeMo
  Guardrails}: A toolkit for controllable and safe {LLM} applications with
  programmable rails,'' in \emph{Proceedings of the 2023 Conference on
  Empirical Methods in Natural Language Processing (EMNLP): System
  Demonstrations}, 2023, pp. 431--445.

\bibitem{debenedetti2025camel}
E.~Debenedetti, I.~Shumailov, T.~Fan, J.~Hayes, N.~Carlini, D.~Fabian, C.~Kern,
  C.~Shi, A.~Terzis, and F.~Tram{\`e}r, ``Defeating prompt injections by
  design,'' \emph{arXiv preprint arXiv:2503.18813}, 2025.

\bibitem{abdelnabi2023indirect}
S.~Abdelnabi, K.~Greshake, S.~Mishra, C.~Endres, T.~Holz, and M.~Fritz, ``Not
  what you've signed up for: Compromising real-world {LLM}-integrated
  applications with indirect prompt injection,'' in \emph{Proceedings of the
  16th ACM Workshop on Artificial Intelligence and Security (AISec)}, 2023, pp.
  79--90.

\bibitem{packer2023memgpt}
C.~Packer, S.~Wooders, K.~Lin, V.~Fang, S.~G. Patil, I.~Stoica, and J.~E.
  Gonzalez, ``{MemGPT}: Towards {LLMs} as operating systems,'' \emph{arXiv
  preprint arXiv:2310.08560}, 2023.

\bibitem{liu2024lost}
N.~F. Liu, K.~Lin, J.~Hewitt, A.~Paranjape, M.~Bevilacqua, F.~Petroni, and
  P.~Liang, ``Lost in the middle: How language models use long contexts,''
  \emph{Transactions of the Association for Computational Linguistics},
  vol.~12, 2024.

\bibitem{liu2024agentbench}
X.~Liu, H.~Yu, H.~Zhang \emph{et~al.}, ``{AgentBench}: Evaluating {LLMs} as
  agents,'' in \emph{International Conference on Learning Representations
  (ICLR)}, 2024.

\bibitem{zhou2024webarena}
S.~Zhou, F.~F. Xu, H.~Zhu \emph{et~al.}, ``{WebArena}: A realistic web
  environment for building autonomous agents,'' in \emph{International
  Conference on Learning Representations (ICLR)}, 2024.

\bibitem{yao2024taubench}
S.~Yao, N.~Shinn, P.~Razavi, and K.~Narasimhan, ``{$\tau$-bench}: A benchmark
  for tool-agent-user interaction in real-world domains,'' in
  \emph{International Conference on Learning Representations (ICLR)}, 2025.

\bibitem{xie2024travelplanner}
J.~Xie, K.~Zhang, J.~Chen, T.~Zhu, R.~Lou, Y.~Tian, Y.~Xiao, and Y.~Su,
  ``{TravelPlanner}: A benchmark for real-world planning with language
  agents,'' in \emph{Proceedings of the 41st International Conference on
  Machine Learning (ICML)}, 2024.

\bibitem{schatzmann2007agenda}
J.~Schatzmann, B.~Thomson, K.~Weilhammer, H.~Ye, and S.~Young, ``Agenda-based
  user simulation for bootstrapping a {POMDP} dialogue system,'' in
  \emph{Proceedings of {NAACL-HLT} 2007, Companion Volume, Short Papers}, 2007,
  pp. 149--152.

\bibitem{thakur2025judging}
A.~S. Thakur, K.~Choudhary, V.~S. Ramayapally, S.~Vaidyanathan, and D.~Hupkes,
  ``Judging the judges: Evaluating alignment and vulnerabilities in
  {LLMs}-as-judges,'' in \emph{Proceedings of the Fourth Workshop on
  Generation, Evaluation and Metrics (GEM)}, 2025, pp. 404--430.

\bibitem{bavaresco2025judges}
A.~Bavaresco, R.~Bernardi, L.~Bertolazzi, D.~Elliott \emph{et~al.}, ``{LLMs}
  instead of human judges? {A} large scale empirical study across 20 {NLP}
  evaluation tasks,'' in \emph{Proceedings of the 63rd Annual Meeting of the
  Association for Computational Linguistics (ACL), Short Papers}, 2025, pp.
  238--255.

\bibitem{kapoor2025agents}
S.~Kapoor, B.~Stroebl, Z.~S. Siegel, N.~Nadgir, and A.~Narayanan, ``{AI} agents
  that matter,'' \emph{Transactions on Machine Learning Research}, 2025.

\bibitem{sculley2015hidden}
D.~Sculley, G.~Holt, D.~Golovin, E.~Davydov, T.~Phillips, D.~Ebner,
  V.~Chaudhary, M.~Young, J.-F. Crespo, and D.~Dennison, ``Hidden technical
  debt in machine learning systems,'' in \emph{Advances in Neural Information
  Processing Systems}, vol.~28, 2015, pp. 2503--2511.

\bibitem{parnin2025copilot}
C.~Parnin, G.~Soares, R.~Pandita, S.~Gulwani, J.~Rich, and A.~Z. Henley,
  ``Building your own product copilot: Challenges, opportunities, and needs,''
  \emph{arXiv preprint arXiv:2312.14231}, 2023.

\end{thebibliography}
